\documentclass[preprint,12pt]{elsarticle}
\biboptions{numbers,sort&compress}
\let\paragraph\elsparagraph
\usepackage[T1]{fontenc}
\usepackage{lmodern,microtype,amsmath,amssymb,amsthm,booktabs,tabularx,array,graphicx,xcolor}
\usepackage{hyperref}
\definecolor{inkblue}{HTML}{174B59}
\hypersetup{colorlinks=true,linkcolor=inkblue,citecolor=inkblue,urlcolor=inkblue,
  pdftitle={What Language Models Forget When They Train on Themselves},
  pdfauthor={Carlo Metta}}
\newtheorem{theorem}{Theorem}

\newcommand{\E}{\mathbb E}
\newcommand{\Var}{\operatorname{Var}}

\newcommand{\KL}{D_{\mathrm{KL}}}
\newcommand{\pp}{\,\text{pp}}

\journal{Neurocomputing}
\date{27 November 2026}
\begin{document}
\newpageafter{abstract}
\begin{frontmatter}

\title{What Language Models Forget \\When They Train on Themselves}

\author[iit,isti]{Carlo Metta\corref{cor1}}
\ead{carlo.metta@iit.it}
\cortext[cor1]{Corresponding author.}

\affiliation[iit]{
  organization={NEST, Istituto Italiano di Tecnologia (IIT)},
  addressline={Piazza San Silvestro 12},
  city={Pisa},
  postcode={56127},
  country={Italy}
}
\affiliation[isti]{
  organization={KDD Lab, ISTI--CNR},
  addressline={Via Giuseppe Moruzzi 1},
  city={Pisa},
  postcode={56124},
  country={Italy}
}

\begin{abstract}
When language models are trained repeatedly on outputs generated by earlier
models, responses with low probability can be lost through sampling.
The resulting decline in diversity is one form of model collapse and can
occur even when aggregate performance remains stable. We propose
\emph{distillation with residual verifier weights} to reduce this source
of degradation when training is guided by a verifier. We use the teacher's probabilities to
compute the contribution of a common lower bound on the weights assigned
by the verifier. The samples are used only to estimate the correction
above that bound. We show that this decomposition preserves the weighted
training objective in expectation. When the verifier assigns the baseline
weight to every response, the normalized training target recovers the
teacher's distribution exactly for every batch. Experiments with synthetic
data and language models show that the method preserves more rare responses
and reduces prediction loss on test data compared with training on weighted
samples alone.
\end{abstract}


\end{frontmatter}

\section{The answer that disappears}
Imagine a language model that describes the same result in several valid ways. Asked
how a change in speed affects the time of a trip, it usually gives the numerical
answer. Occasionally it adds a useful explanation: at fixed distance, doubling
the speed halves the time. A short synthetic batch can easily contain the
answer and omit the explanation. A successor trained on that batch may still
get full marks on the question. An evaluator would have to ask a different
question to discover what was lost.

The probability of a very rare response can change long before an average
score moves. If a valid alternative has probability $2\%$, twelve independent
draws miss it with probability $0.98^{12}\simeq 78.5\%$. The missing
alternative supplies no gradient in its favor when the training target consists
of the twelve observed answers. For an empirical fit over discrete outcomes,
its estimated probability is zero. A neural network can still assign
nonzero probability to the alternative through generalization or an existing
parameterization. The sample has nevertheless stopped carrying the evidence
for it.

We use \emph{autophagy} for the process in which generated outputs re-enter
the training stream of the same model or its successors. This can happen in a
deliberate self training pipeline or indirectly through a shared corpus.
\emph{Model collapse} describes degradation across that process, such as the
disappearance of rare events, contraction of diversity, or a drop in performance
on a reference distribution. Previous studies observed these behaviors in
discrete, continuous, image and text settings, under different assumptions
about sampling and fitting \citep{shumailov2024,alemohammad2024,seddik2024,suresh2025}.
The incidence and severity depend on what happens to the real data, how the
synthetic data are chosen and how the model is updated.

\begin{figure}[tb]
\centering
\includegraphics[width=\linewidth]{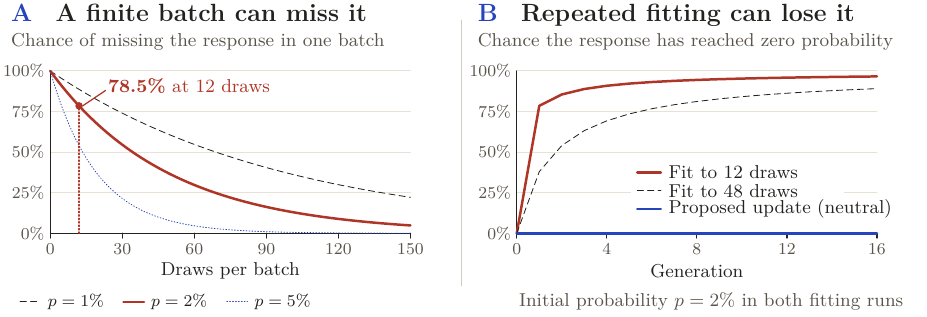}
\caption{A rare valid response can disappear without an adverse verdict.
\textbf{Left:} exact probability of missing a response in one independent batch.
\textbf{Right:} exact probability that a two-outcome empirical model has lost
the $2\%$ outcome by a given generation, using the binomial transition law
at a fixed batch size. The proposed update retains the initial distribution when all verifier weights equal their lower bound.}
\label{fig:rare}
\end{figure}

\subsection{When loss, diversity and progress diverge}
Three quantities guide the argument. \emph{Correctness} asks whether an
answer satisfies an external criterion. \emph{Diversity} asks how probability is
distributed among alternatives. \emph{Progress} asks whether quality improves
as the system consumes more training data or computation. A model can become
more correct and less diverse when a filter rewards answers that are easy to
verify. Quality can also flatten while the rare tail is still changing. These
outcomes call for separate measurements.

For a finite set of answers with probabilities $p_i$, a simple diversity
measure is $H(p)=1-\sum_i p_i^2$, the probability that two independent
draws differ. If each successor exactly fits the frequencies of $N$ draws
from its predecessor, $\E H(p_g)=H(p_0)(1-1/N)^g$. The mean probability of
each answer still equals its initial probability. Individual lineages can lose
an answer permanently under this rule while the average across lineages
preserves its mass. Figure~\ref{fig:rare} illustrates the distinction.
Appendix~\ref{app:dynamics} separates the part of diversity change due to
randomness from the part due to systematic changes, such as filtering.
This elementary decay law applies to empirical categorical fitting. Neural
approximations, decoding choices and real-data refresh must enter a model
before it can predict an actual LLM trajectory
\citep{suresh2025,dohmatob2024,zhang2026}.

A plateau can arise for a different reason. Scaling laws describe how loss
responds to resources in measured regimes
\citep{kaplan2020,hoffmann2022}. Limited access to fresh, suitable human text
can eventually make extra training tokens less valuable, with the timing
depending on cost, data reuse and the definition of usable data
\citep{villalobos2024,muennighoff2025}. Even in one training round,
the effect of synthetic data depends on how it was generated and mixed.
In pretraining experiments, rephrased natural text and
freely generated textbook-style text behave differently
\citep{kang2025}. A verifier can also impose its own
ceiling: a loop can improve early by learning what the verifier rewards and
then asymptote toward the verifier's preferences
\citep{yi2026}. These are distinct claims about the source of a plateau.
A change in test time computation can improve reasoning on some tasks without
adding training text \citep{snell2025}. This leaves a practical question: how can a model learn from verifier
feedback without discarding probabilities just because some responses were
absent from a training batch?

We propose distillation with residual verifier weights for recursive
training. The key step is to use the teacher distribution to account for
a weight that every response is guaranteed to receive. Samples then
estimate only the additional weight assigned by the verifier. We show
that the resulting loss has the same expectation as training on weighted
samples and that the target exactly preserves the teacher distribution
when all weights equal their lower bound. The same analysis quantifies
how the error in the target grows as the verifier assigns different
weights. We then test whether this reduction in sampling error helps
preserve rare answers and predictive accuracy over successive rounds,
using the same verification budget for the methods compared.

\section{What keeps the loop open?}
The same word, such as \emph{synthetic}, covers different information flows. A
resampled answer repeats an inference the model can already make. A synthetic
geometry problem can be paired with a valid proof produced by a symbolic
engine, and a proposed program can be executed against an independent test.
The resulting supervision may capture constraints that were absent from the
model's raw generation probabilities. Synthetic curricula and verified
reasoning exploit this distinction in different ways
\citep{gunasekar2023,zelikman2022,trinh2024,deepseek2025}.
The relevant question is what enters the loop and what survives it.

\paragraph{Keep the original evidence available.}
\citet{gerstgrasser2024} compare replacement with accumulation of real and
generated data, obtaining bounded error under a studied linear model and
stable behavior in their empirical accumulation settings. \citet{kazdan2025}
also examine a setting with a fixed training budget and access to an accumulating
pool. The frequency with which the learner actually sees original data matters.
For image generation, \citet{alemohammad2024} analyze how fresh real data can
interrupt a self-consuming process. More abstractly, the consequences of
replaying earlier outputs depend on the standard of generation that the learner
must meet \citep{racca2026}.

\paragraph{Document selection.}
Keeping earlier data available gives the model a wider pool to learn
from. Which parts of that pool it actually sees depends on how the
examples are generated and selected. \citet{holtzman2020} show that
different decoding strategies can produce text with very different
levels of diversity from the same model. In recursive training, this
choice shapes the material available to the next generation.
\citet{qiao2026} show that selection can compound the problem when it
systematically favors some parts of the distribution over others.

\citet{gambetta2026} study whether the model's own expectations can guide
a better choice. In their experiments, repeated training on text that
the model already predicts well is associated with a greater loss of
diversity. They propose using perplexity to give more weight in the
selection process to documents that the current model finds harder to
predict. As the model learns, the ranking can change. The strategy
reduced the concentration of probability on a few tokens and helped
preserve the model's ability to recognize plausible continuations.

The rule can rank documents of unknown origin. In the experiments
with a mixture of human and generated text, most of the selected
documents were written by humans. The study thus points to two factors
that matter together: the material available in the corpus and what
the model already knows how to predict. This relationship fits the
broader account of human and AI coevolution developed by
\citet{pedreschi2024}. Human choices about what to publish and retain
shape the data available to future models, and generated text can in
turn influence what people read and write.

Perplexity can guide the choice of documents to revisit. When the aim
is also to improve the correctness of a response, a verifier can
supply feedback tied to the task itself.

\paragraph{Change the training objective or introduce verification.}
ForTIFAI reduces the influence of highly confident synthetic tokens with
confidence-aware losses \citep{fortifai2026}. Neon exploits structural
sampling bias in self-trained image generators through negative extrapolation
\citep{neon2026}. \citet{fu2025selfverification} use a fixed model trained
on the original data to score generated responses and select which examples
to pass to the next generation. \citet{yi2026} study filtering by an
external verifier. Their analysis shows why early gains can level off as
the model approaches what the verifier can teach it. These studies ask
how verification changes the data used for training. We ask how to
estimate a given objective defined by verifier weights when only a finite
sample can be checked.

\begin{table}[tb]
\centering\small
\caption{Representative interventions differ in the stage they change and
the source of information they use.}
\label{tab:review}
\begin{tabularx}{\linewidth}{@{}>{\raggedright\arraybackslash}p{0.26\linewidth}X X@{}}
\toprule
Intervention & What it uses & What it changes \\
\midrule
Real-data accumulation & Retained real examples and a growing synthetic pool
\citep{gerstgrasser2024,kazdan2025} & Composition and reuse of the training set \\
Perplexity selection & Surprise under the current model
\citep{gambetta2026} & Which documents are selected for fine-tuning \\
Confidence-aware loss & Model confidence on synthetic tokens
\citep{fortifai2026} & Contribution of each token to the training loss \\
Verifier filtering & A human or model verdict on a generated output
\citep{fu2025selfverification,yi2026} & Which sampled outputs contribute to training \\
Distillation with residual verifier weights (this work) &
Teacher probabilities and bounded verifier weights
& How the same weighted target is estimated from a batch \\
\bottomrule
\end{tabularx}
\end{table}

\paragraph{Distillation and estimation.}
Distillation uses the teacher's probabilities as training targets
\citep{hinton2015}. The term \emph{Residual Distillation} was used by
\citet{li2020residual} in a different sense, for training networks that
can later be deployed without residual connections. Here the residual
is the portion of a verifier weight above its lower bound.

Computing part of an expectation directly and estimating the rest from a
sample is a standard use of a control variate \citep{owen2013}.
\citet{hayakawa2025diffusion} use this principle to estimate targets
in discrete diffusion distillation, and \citet{oh2026} use a baseline
derived from the reverse KL divergence to reduce gradient variance in
language model distillation. Our construction uses a known lower bound
on the verifier weights so that both terms in the target are nonnegative.
This choice preserves the weighted loss in expectation and makes the
normalized target exact for every batch when all verifier weights equal
the lower bound.

\section{Distillation with residual verifier weights}
Return to the model that gives several valid explanations. Suppose a verifier
has new evidence about one kind of answer. A conventional update samples
answers, scores them, and learns from their weighted frequencies. Everything
that happened to appear in the batch can be reinforced. An answer that did
not appear gets zero weight, even when the verifier's revision had nothing
to do with it.

We propose an update that gives every response a share of the training
target based on its teacher probability. Only the additional weight
assigned by the verifier is estimated from sampled responses.

The teacher probabilities are available in the setting we study. Let $p_i$
be the teacher's probability of outcome $i$, $f_i$ its frequency in a batch of
$N$ independent draws, and $w_i$ its verifier weight. We assume that the
verifier has a documented range $0<c\le w_i\le C$ and that it scores
individual outcomes deterministically for a given update. A uniform,
neutral update is declared by the protocol with $c=C$. The lower bound
comes from the scoring rule, such as a bounded penalty, and applies even to
unseen outcomes.

The population target before normalization is $p_iw_i$. Ordinary weighted
sampling estimates it by $w_if_i$. We use the estimator
\begin{equation}
\label{eq:main}
\underbrace{\widehat T_i}_{\text{training weight}}
=\underbrace{cp_i}_{\text{teacher component}}
 +\underbrace{(w_i-c)f_i}_{\text{sampled correction}} .
\end{equation}
The teacher component is available in full at a fixed context. The verifier
is needed only where the sample frequency is nonzero. Dividing the target
by its sum gives an interpretable probability distribution. For training,
we use the weights before division so the expected objective is the same
as that of ordinary weighted sampling.

\begin{figure}[tb]
\centering
\includegraphics[width=\linewidth]{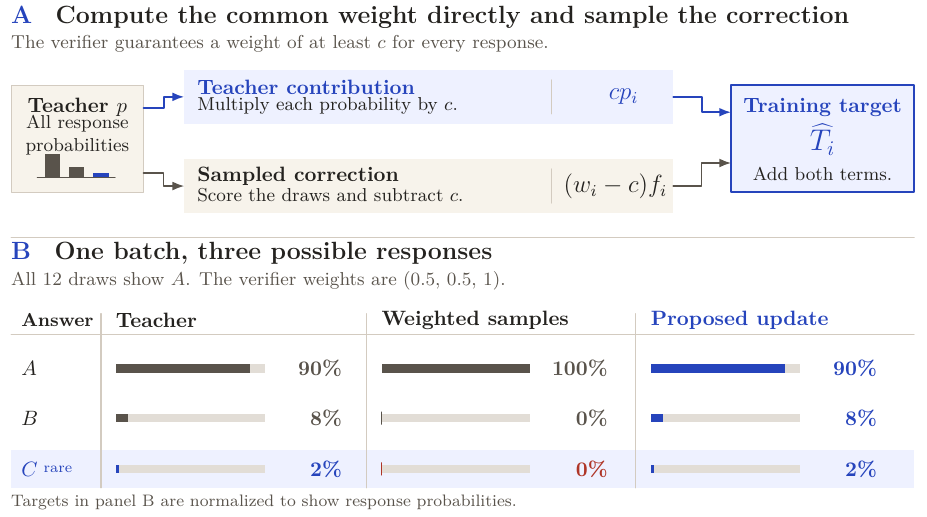}
\caption{Distillation with residual verifier weights.
\textbf{A.} The teacher supplies the probabilities for the common
weight $c$ for every response. The verifier is consulted on sampled
responses to estimate the weight above $c$. The two contributions
are added before computing the loss.
\textbf{B.} In the example in the text, the batch contains only response
$A$. The verifier would give $C$ more weight, but the batch never queries
it. The proposed target retains the teacher's $2\%$ probability for $C$ after
normalization. The normalized sampled target gives $C$ zero.
The TikZ source for the schematic was prepared with assistance from
OpenAI Codex (GPT-6).}
\label{fig:method}
\end{figure}

\paragraph{One batch, two outcomes for the same rare answer.}
Consider three valid responses with teacher probabilities $(0.90,0.08,0.02)$.
Suppose all twelve draws show the first response. A neutral resampling target
is $(1,0,0)$ while the residual target is exactly $(0.90,0.08,0.02)$.
Now let a new verifier reward the third response with weight $1$ and assign
weight $0.5$ to the others. The ideal weighted distribution gives the third
response probability $0.02/(0.45+0.04+0.02)\simeq3.92\%$. A batch that misses
it cannot measure the reward. The residual update on the same twelve draws
still assigns it $2\%$ after normalization, whereas ordinary sampling gives
it zero. The method safeguards the known probability while leaving the
unobserved correction unresolved. Figure~\ref{fig:method} shows how
the two terms are computed and what the update does to this batch.

\begin{theorem}[Neutral updates and finite batch error]
\label{thm:main}
At a fixed context, $\widehat T$ in Eq.~\eqref{eq:main} is nonnegative,
$\E\widehat T_i=p_iw_i$, and $c\le\sum_i\widehat T_i\le C$ for every batch.
The normalized target is at least $(c/C)p_i$ in each coordinate. When
$w_i=c$ for every outcome, the normalized target equals $p$ in every batch.
The mean squared error of the unnormalized target is
\begin{equation}
\label{eq:mse}
\E\|\widehat T-p\odot w\|_2^2
=\frac{1}{N}\sum_i(w_i-c)^2 p_i(1-p_i)
\le \frac{(C-c)^2}{N}H(p).
\end{equation}
\end{theorem}

For comparison, ordinary sampling has the same expression with $w_i^2$
in place of $(w_i-c)^2$. Its error at a uniform weight $c$ is still
$c^2H(p)/N$. The variance in Eq.~\eqref{eq:mse} follows from a control
variate, and the lower bound keeps the correction interpretable as a
nonnegative training weight. The theorem concerns the finite batch target.
When the student starts from the teacher, the neutral soft gradient is
zero. A system can also skip a declared neutral update explicitly, as in
the experiments that use the previous model as the teacher. The weighted likelihood,
proofs and conditions on optimizer state are in Appendix~\ref{app:estimation}.

\paragraph{Use each verification efficiently.}
Repeated samples of the same outcome carry the same score when the
verifier is deterministic. The set-conditioned variant replaces $f_i$ by
its expected value given the observed set. This preserves the expected
update and reduces covariance at a fixed student parameter. The inclusion
variant uses the probability of seeing an outcome at least once to estimate
each correction. These are applications of conditioning and
Horvitz--Thompson weighting \citep{kool2020,horvitz1952}. An unchanged
verifier can also reuse past batches drawn from the same teacher. The
comparisons below give ordinary sampling the same opportunity to accumulate
those observations. Conditions and formulas appear in
Appendix~\ref{app:occupancy}.

A fixed teacher can preserve its original probabilities over many rounds.
A current teacher can adapt those probabilities using earlier corrections.
To avoid applying old evidence as though it were new, the system must
record what was previously incorporated. If verification stops changing the
weighted objective, neutral residual updates preserve it. If the verifier
starts rewarding invalid outcomes, the residual update estimates the
resulting objective more faithfully. It therefore addresses the noise in
the update, and its performance still depends on the information entering it.

\section{What survived the next round?}
We tested increasingly expressive systems. A neural generator
lets us distinguish correctness from the preservation of rare valid options.
Character Transformers test whether the same estimator improves language
modeling on held-out text. SmolLM2-135M tests whether the effect persists
with a pretrained subword vocabulary. In each paired comparison, the
two methods start from the same model and use the same scoring rule, draw
budget and scheduled optimizer steps. Computing or retaining teacher
probabilities has a cost. The experiments match information from the
verifier and optimizer steps rather than independently matched compute
or wall time. We compute confidence intervals for differences between methods by
resampling entire pairs of training runs with replacement.

\paragraph{Figure preparation.}
The analytical and empirical plots can be reproduced from the formulas,
the stored experimental summaries and the Python and TikZ sources
included with the manuscript. OpenAI Codex (GPT-6) assisted in developing
the plotting code. The plots use the underlying results supplied to that
code.

\subsection{A good average can hide a depleted tail}
The generator has 32 contexts and 64 possible answers per
context. An answer consists of one of 32 styles and a binary value, one
of which is correct. The eight least common styles define the rare group.
Correctness is the probability assigned to the correct value across all
styles. Coverage is the fraction of contexts where the total probability
of rare, correct answers remains at least half its initial value. A
graded verifier scores correctness and also assigns outcome specific
utilities, so one observed score does not reveal all unseen scores.

In 40 paired runs, ordinary accumulation retained rare answer coverage of
$75.86\%$ at the final round. Inclusion weighted residual accumulation
reached $80.94\%$, an increase of $5.08\pp$ (paired 95\% interval $[2.73,7.35]$).
Mean correctness changed from $96.519\%$ to $96.604\%$ ($+0.085\pp$,
interval $[0.041,0.130]$). The inclusion variant also reduced the KL
divergence to the exact weighted reference by $0.07387$ nats
(interval $[0.07196,0.07581]$ for the reduction). The plain residual
accumulator attained $82.42\%$ coverage. The inclusion variant's clearest
benefit over the plain residual accumulator was closer fit to the ideal
reference, while the plain residual had higher mean coverage.

\begin{figure}[tb]
\centering
\includegraphics[width=\linewidth]{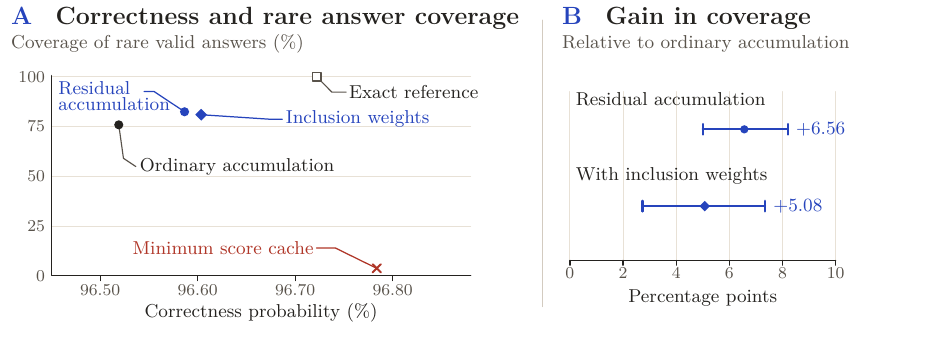}
\caption{Correctness and rare answer coverage after the last round.
\textbf{A.} Each point is the mean of 40 runs. The weighted reference
uses every outcome score. \textbf{B.} The gain in coverage relative
to ordinary accumulation is computed on paired runs. Lines show the
95\% confidence intervals.}
\label{fig:rarecoverage}
\end{figure}

A different way of simplifying the update substituted the lowest allowable
score for every outcome that the cache had never seen. This approach
attained $96.784\%$ correctness and just $3.75\%$ coverage. It is an
example of an update that improves an aggregate score while severely
depleting the rare answers. Figure~\ref{fig:rarecoverage} shows the
trade-off using results on the same set of runs.

\subsection{A language model test}
The character Transformers learn initially from Shakespeare and adapt
on prefixes from Melville or Bryant. On these two experiments, residual
training reduces held-out next-character loss relative to ordinary sampled
training from the same fixed teacher. The differences range from $-0.064$
to $-0.071$ nats per character, across the previous and adaptation
domains. Appendix~\ref{app:protocol} gives the individual paired intervals.
The verifier checks sampled next characters against the observed continuation.

We then use SmolLM2-135M \citep{smollm2025} and train a rank-eight LoRA
adapter on the output head \citep{hu2022}. The pretrained backbone
and evaluation prefixes are shared, while the training prefixes,
sampling and adapter initialization vary across 20 paired replicates.
Each run has six rounds, with verification at rounds 1, 3 and 5. The
loss measures how well the model predicts held-out continuations from
Shakespeare and Jane Austen.

\begin{figure}[tb]
\centering
\includegraphics[width=\linewidth]{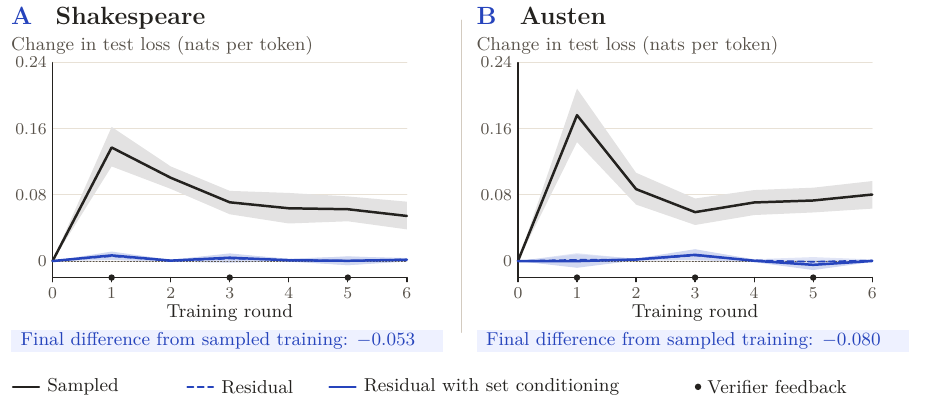}
\caption{Change in loss on test data across six rounds of SmolLM2
training with an output adapter and a fixed teacher. Each trajectory
starts at the loss of the initial model. Shading shows pointwise 95\%
bootstrap intervals over the 20 seeds. Filled marks on the x axis indicate
rounds with verifier feedback.}
\label{fig:smol}
\end{figure}

The fixed teacher sampled baseline ends at 3.5564 and 3.7894 nats per
subword on Shakespeare and Austen. The set-conditioned residual
variant ends at 3.5034 and 3.7091, paired differences of $-0.0530$
($[-0.0699,-0.0369]$) and $-0.0804$ ($[-0.0971,-0.0636]$).
It stays close to the frozen model's 3.5019 and 3.7090. We also compare the methods when each uses its own model from the
preceding round as the teacher. Both methods skip rounds in which
the verifier provides no correction. In this setting, the residual
method that conditions on the set of distinct outcomes observed in
the sample yields lower test loss than training on weighted samples
alone. These
observations favor a stability interpretation: the update offsets much
of the degradation induced by sampling.

On fixed prefixes, we evaluate the fraction of next token
alternatives initially ranked 9--16 that retain at least half their
original probabilities. The residual variants that use a fixed teacher retain all
of these alternatives in this experiment. Ordinary fixed teacher
sampling retains $91.94\%$ on Shakespeare and $89.46\%$ on Austen.
This diagnostic reports probability retention at a fixed prefix.
Assessing diversity of free running answers requires a sequence level test.

\subsection{A separate safeguard for answers that must remain possible}
For certain prompts, a practitioner can name concrete completions that
should remain available. A probability floor can then be enforced directly
at generation time. We apply an existing class of constrained KL
projections \citep{fauss2017,khalifa2021} to an explicit bank of complete
answers, where each completion must retain a specified fraction of its
initial probability. The nearest feasible distribution can be sampled by
mixing the current generator with the stored answers that need more mass.
A development in on-policy distillation, SPOD, instead uses a soft floor
during training to protect successful decisions \citep{zhong2026}.

In the earlier SmolLM2 GPU pilot with two seeds, we applied this correction
to saved probabilities for complete canonical answers, including the
end-of-sequence token. Under the repeated filter method, rare answer
coverage rose from $0\%$ to $100\%$ on the audited training context
prompts, by enforcement of the constraint. Correctness within
canonical answers changed from $96.67\%$ to $96.36\%$.
Absolute probability of a correct canonical answer changed from
$92.45\%$ to $92.21\%$, and mean total variation was $1.43\pp$.
The floor was applied to both rare style values without selecting
by ground truth correctness. The audit thus measures the empirical
cost of meeting the constraint on this bank. Appendix~\ref{app:projection}
gives the closed form and relates its cost to the maximum change in
bounded quality.

\begin{figure}[tb]
\centering
\includegraphics[width=\linewidth]{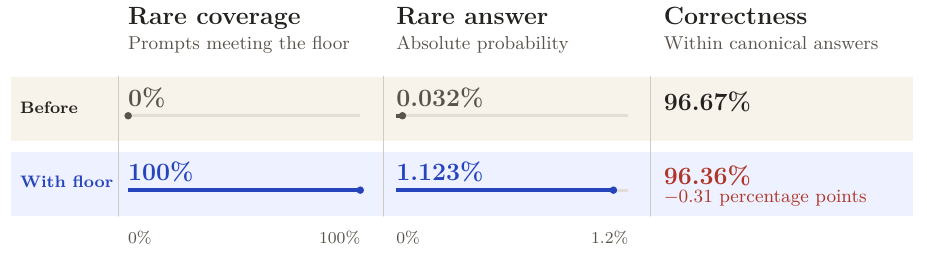}
\caption{Effect of the probability floor on the saved predictions
from the pilot with two seeds. The floor guarantees coverage of the
named rare answers. The middle column shows the change in absolute
probability of a rare valid canonical answer. The right column reports
the cost in correctness conditional on producing a canonical answer.}
\label{fig:audit}
\end{figure}

\section{The trajectories that matter next}
Consider three possible trajectories. In the first, synthetic web text
gradually displaces material that carried less common examples. A model
trained on the resulting stream can retain fluency while losing coverage
on small communities, minority dialects or unusual tasks. A fixed human
evaluation panel, with named tail groups and documented provenance,
would reveal changes that a global average can conceal
\citep{bender2018,dohmatob2024}. This scenario predicts that the first
measurable losses will be selective. It can be tested with mixtures whose
source and decoding policy are known.

In the second trajectory, a shared verifier makes the loop productive.
Examples generated cheaply can be paired with an independently
checkable outcome. Training can improve within the verifier's domain
and plateau when further samples repeat the same signal. The useful
experiment varies verifier error and freshness separately from the
number of samples per round, and follows both correct rare alternatives
and failures the verifier favors. It would test how far the finite batch
guarantee remains useful as more of the limiting error comes from the
verifier itself \citep{yi2026,trinh2024}.

In the third trajectory, verified synthetic feedback is coupled with
fresh human data and new sources of supervision. This setting can sustain
improvement if genuinely new evidence arrives, even when a large part of
the training stream is synthetic. A reliable test would log data reuse and
verification costs, measure progress on newly collected and held-out
tasks, and include a comparison to perplexity selection,
confidence-aware objectives and ordinary accumulated training. We did not compare our update directly with document
selection by perplexity \citep{gambetta2026} or with training losses
based on model confidence \citep{fortifai2026}.

The current evidence spans a synthetic task, small character models
and one frozen pretrained backbone with a trained output adapter.
Teacher probabilities are available in these experiments, as they would
be in an open weight training pipeline. For a web crawl containing
unattributed generated text, that information is often absent. Larger,
more open ended experiments would also need to assess verifier bias,
quality of free running sequences, and the cost of retaining or recomputing
teacher probabilities. Our exact statements concern targets under the
assumptions of Theorem~\ref{thm:main}; the experiments measure how much of
that advantage survives fitting.

\section{Conclusion}

A model can keep giving the correct answer while losing one of the
valid explanations it used to offer. In recursive training, an explanation
that happens to be absent from one batch can become less likely to appear
in the next. The omission and the rejection of an incorrect answer may
look the same in the resulting training data. They call for different
updates. An omission reflects what the batch happened to contain. A
rejection can provide a reason to change what the model predicts.

Our update makes that distinction explicit. It retains the
part of the training target that can be computed from the teacher's
probabilities and uses the sampled responses to estimate the correction
supplied by the verifier. This preserves the intended weighted objective
in expectation. When the verifier calls for no correction, the training
target recovers the teacher's distribution exactly for every batch.

The experiments show why this matters. On the task where rare valid
responses were known, residual accumulation retained more of them than
ordinary accumulation at the same number of verifier queries. In the
language experiments, distillation with residual verifier weights reduced prediction loss on
test data relative to training on weighted samples alone. With SmolLM2
and a fixed teacher, the main benefit was that test loss stayed close to
its initial value over successive rounds. In this setting, the method
helped preserve what the model could already do.

\paragraph{Limitations.}
The guarantee applies to the training target. How closely the trained
model follows that target depends on how well it can fit it. The method
requires access to the teacher's probabilities and a known positive
lower bound on the verifier weights. A verifier that systematically
favors incorrect answers can still steer the model toward them. Our
experiments with a pretrained model update only its output adapter,
and the main retention measure tracks alternatives for the next token
at fixed prefixes. The extent to which these results carry over to
training the full model and to diversity across complete responses
remains an empirical question.

\paragraph{Future work.}
Longer experiments across several language models should follow two
outcomes together: whether rare valid responses remain available and
whether the model improves on tasks for which the verifier supplies
new evidence. Varying the batch size and the verifier's error rate
independently would help establish when deterioration is driven by
sampling and when further progress is limited by the feedback itself.
A direct comparison with document selection by perplexity
\citep{gambetta2026} and losses based on model confidence
\citep{fortifai2026} would help determine whether these approaches
preserve the same kinds of responses and whether their benefits
can be combined.

\section*{Data availability}
The data and scripts for reproducing the plots accompany the manuscript
in the source package.

\section*{Declaration of generative AI and AI-assisted technologies in the manuscript preparation process}
The author used OpenAI Codex (GPT-6) to assist with drafting and editing
parts of the manuscript and preparing the code for the plots and the
TikZ schematic. The author reviewed the material and takes responsibility
for the final manuscript.

\clearpage
\bibliographystyle{elsarticle-num-names}
\bibliography{references}
\clearpage
\appendix
\renewcommand{\thesection}{\Alph{section}}
\makeatletter
\let\neuro@seccntformat\@seccntformat
\renewcommand{\@seccntformat}[1]{%
  \ifcsname neuro@prefix@#1\endcsname
    \csname neuro@prefix@#1\endcsname
  \fi
  \neuro@seccntformat{#1}}
\newcommand{\neuro@prefix@section}{\appendixname~}
\makeatother
\section{A quantitative account of the feedback loop}
\label{app:dynamics}
Let $p_g$ be a distribution on a finite response space at generation $g$.
Given the history $\mathcal F_g$, define the conditional drift $b_g$ and the
centered error $\xi_g$ by
\[
p_{g+1}=p_g+b_g+\xi_g,\qquad
b_g=\E[p_{g+1}-p_g\mid\mathcal F_g],\qquad
\E[\xi_g\mid\mathcal F_g]=0.
\]
Write $\Sigma_g=\E[\xi_g\xi_g^\top\mid\mathcal F_g]$. Expanding the squared
norm gives the exact conditional balance
\begin{equation}
\label{eq:balance}
\E[H(p_{g+1})\mid\mathcal F_g]
=H(p_g)-2p_g^\top b_g-\|b_g\|_2^2-\mathrm{tr}\,\Sigma_g .
\end{equation}
For expected quality $Q(p)=\sum_i p_i u_i$ with fixed scores $u_i\in[0,1]$,
linearity gives
\[
\E[Q(p_{g+1})\mid\mathcal F_g]=Q(p_g)+u^\top b_g.
\]
Sampling variability subtracts from expected diversity in
Eq.~\eqref{eq:balance}. Its contribution to the mean quality in that round
is zero. A systematic filter or fitting bias can affect both. For the
categorical empirical update, $b_g=0$ and
$\Sigma_g=(\operatorname{diag}(p_g)-p_gp_g^\top)/N$.
Iteration gives the discrete law in the main text. At fixed $N$, the rare
two-outcome example uses the finite Markov chain
\[
K_{ij}=\Pr\{\operatorname{Binomial}(N,i/N)=j\},\qquad 0\leq i,j\leq N .
\]
The initial count distribution is $\operatorname{Binomial}(N,p_0)$.
The mass at count zero is the extinction probability because zero is
absorbing. The continuous approximation below plays no role in that figure.

\paragraph{A diffusion model with refresh and selection.}
Under a specified diffusion approximation
$dp=b(p,t)dt+S(p,t)dW_t$, It\^o's formula gives
\[
\frac{d}{dt}\E H(p_t)
=-\E[2p_t^\top b(p_t,t)+\operatorname{tr}(SS^\top)].
\]
For example, take categorical sampling covariance
$SS^\top=(\operatorname{diag}(p)-pp^\top)/N(t)$ and
drift $b_i=\mu(r_i-p_i)+\kappa p_i(u_i-Q)$, where $r$ is a refresh distribution,
$\mu$ its strength, and $\kappa$ the selection intensity. With binary
correctness $u$,
\begin{align*}
\frac{d}{dt}\E Q &=
\mu(Q(r)-\E Q)+\kappa\E[Q(1-Q)],\\
\frac{d}{dt}\E H &=
2\mu\E[\|p\|^2-p^\top r]
-2\kappa\E\bigl[\textstyle\sum_i p_i^2u_i-Q\|p\|^2\bigr]
-\E[H/N(t)].
\end{align*}
These are moment balances. Prediction requires a specified distribution,
closure, or independently estimated drift and covariance. Repeated token
sampling from a trained network need not follow categorical empirical fitting.

\section{The residual target and its gradient}
\label{app:estimation}
\begin{proof}[Proof of Theorem~\ref{thm:main}]
Nonnegativity follows from $w_i-c\geq0$. Because $\E f_i=p_i$,
$\E\widehat T_i=cp_i+(w_i-c)p_i=p_iw_i$. The total is
$c+\sum_i(w_i-c)f_i\in[c,C]$. Dividing $\widehat T_i\geq cp_i$ by
this total proves the floor. If all $w_i=c$, the random term vanishes.
Each component has variance $(w_i-c)^2p_i(1-p_i)/N$, and its noise has
mean zero. Summing component variances gives Eq.~\eqref{eq:mse}.
\end{proof}

Let $T=p\odot w$, $Z=\sum_i T_i$, $q=T/Z$ and
$\widehat q=\widehat T/\widehat Z$, with
$\widehat Z=\sum_i\widehat T_i$. Normalization generally introduces
ratio bias. The error identity
$\widehat q-q=(\widehat T-T-q(\widehat Z-Z))/\widehat Z$
implies
\[
\E\|\widehat q-q\|_2^2
\leq \frac{2(C-c)^2}{Nc^2}\left(H(p)+\frac14\right).
\]
Indeed, $\widehat Z\ge c$, $\|q\|_2\le 1$, and
$\Var\widehat Z=\Var_p(w)/N\le(C-c)^2/(4N)$.
If $w_i=e^{v_i}$ and the bounds equal the extrema of the weights,
the dimensionless factor is $(C/c-1)^2=(e^{\max v-\min v}-1)^2$.
It is quadratic to leading order in the verifier's log-weight range.

For a student distribution $p_\theta$, minimize
\[
\widehat L_c(\theta)
 = c\,\mathrm{CE}(p,p_\theta)
 + \frac{1}{N}\sum_{n=1}^N
 (w(Y_n)-c)[-\log p_\theta(Y_n)],\quad Y_n\sim p.
\]
Its expectation is $\E_{Y\sim p}[w(Y)(-\log p_\theta(Y))]$.
At $p_\theta=p$ with identical teacher and student parameters,
the exact soft term has zero gradient. With
$s(Y)=\nabla_\theta\log p_\theta(Y)$ at that point, the trace of the
gradient covariance is
\[
\frac{1}{N}\left(\E[(w-c)^2\|s\|^2]-\|\E[ws]\|^2\right).
\]
This follows from independence of the draws and $\E s=0$, as in the
usual score-function identity \citep{williams1992}. Ordinary weighted
sampling has the same mean gradient and replaces $(w-c)^2$ by $w^2$.
The comparison concerns the warm start for this gradient. Nonzero
weight decay, momentum or dropout can still alter a real model with a zero
data gradient. An explicit skip with a known neutral range avoids those
effects, and the current teacher experiments compare against the same
skip rule for hard targets.

For full autoregressive sequences, averaging soft next-token
cross-entropy along prefixes drawn from the teacher is an unbiased estimate
of the soft sequence term by the chain rule. At identical conditional
teacher and student distributions, each such conditional gradient vanishes.
For nonneutral updates, sampled prefixes can add variance to this soft
term away from the teacher. Our language experiments implement exact
teacher probabilities at the given prefixes, with sampled next token scores.
They therefore test the fixed context estimator directly.

\section{Observed sets and repeated verification}
\label{app:occupancy}
Let $S$ be the set of distinct outcomes in $N$ draws and
$h_i(S)=\E[f_i\mid S]$. The set-conditioned version of
Eq.~\eqref{eq:main} uses $h_i$ in place of $f_i$. Given $S$, the scores
are known where $h_i$ can be nonzero, so this is exactly
$\E[\widehat T\mid S]$. The law of total covariance gives
$\operatorname{Cov}(\E[\widehat T\mid S])\preceq
 \operatorname{Cov}(\widehat T)$.
An unnormalized cross-entropy gradient at any fixed parameter is a
linear transformation of the target, so the covariance ordering carries over.
This with-replacement occupancy calculation is related to the
without-replacement estimator of \citet{kool2020}.
For a nonempty observed set, let
$v_i=p_i/\sum_{j\in S}p_j$ and
$F_i(z)=\sum_{k=1}^{N}v_i^{k-1}z^k/k!$. Then
\[
h_i(S)=
\frac{[z^N]\bigl(zF'_i(z)\prod_{j\in S\setminus\{i\}}F_j(z)\bigr)}
 {N[z^N]\prod_{j\in S}F_j(z)}\quad(i\in S).
\]
A count vector has conditional weight proportional to
$\prod_i v_i^{k_i}/k_i!$ for positive counts summing to $N$.
Multiplying by $k_i$ gives the numerator; the common scale
$\prod_i v_i$ cancels. Positive polynomial convolutions compute the
ratio without alternating inclusion--exclusion. When every draw
is distinct, conditioning yields the original frequencies.

A cheaper componentwise substitute uses
$\pi_i=1-(1-p_i)^N$ and
$f_i^{\rm inc}=p_i\mathbf1_{\{i\in S\}}/\pi_i$ for $p_i>0$, with zero
for $p_i=0$. This is $\E[f_i\mid\mathbf1_{\{i\in S\}}]$ and is
an inverse-inclusion estimator \citep{horvitz1952}. The tower property
orders the component variances of $f_i^{\rm inc}$, $h_i$ and $f_i$
from smallest to largest. Different outcomes are conditioned on
different events in the inclusion estimator, so this argument gives
no joint covariance order relative to set conditioning. The sum of the
inclusion weights is random and the $c/C$ normalized floor does not
follow for that variant.

If draws come from the same fixed teacher with unchanged weights,
one can use the total count across batches in either estimator.
The comparisons with accumulation reset the cache only where
the verifier potential changes. If repeated scoring of the same outcome
produces independent noisy measurements rather than a deterministic
verdict, those repetitions can carry information about the score itself.

\section{A probability floor for named sequences}
\label{app:projection}
Let $P$ be the current distribution of complete sequences, $S$ a finite
set of distinct named sequences, and $\ell_s=\rho P_0(s)$ their
required probabilities. Suppose $0<\rho<1$ and $P(s)>0$ on $S$.
Take $\ell_y=0$ elsewhere and let $L=\sum_s\ell_s<1$. The
minimum-$\KL(Q\Vert P)$ distribution subject to $Q(y)\geq\ell_y$ is
\begin{equation}
Q^*(y)=\lambda P(y)+\mathbf1_{\{y\in S\}}(\ell_y-\lambda P(y))_+,
\end{equation}
where the unique $\lambda\in(0,1]$ normalizes the right-hand side.
The objective is strictly convex on the support of $P$; the
unconstrained probabilities share the multiplier $\lambda$, with the
active coordinates at their floors. This is the lower-bound case of
band-constrained projection \citep[Corollary~1]{fauss2017}.
For the active set $A$, $\lambda=(1-\sum_{s\in A}\ell_s)/
(1-\sum_{s\in A}P(s))\geq1-L$.

Any solution must add at least $D=\sum_{s\in S}(\ell_s-P(s))_+$ probability to
the originally deficient outcomes. The projection increases exactly those
coordinates and sets them at their floors. It therefore has total
variation $D$, also the minimum over feasible distributions. For any score
$u\in[0,1]$ this gives $|\E_{Q^*}u-\E_Pu|\leq D$.
The pointwise log-loss increase is at most $-\log\lambda$ on the
support of $P$. The same distribution can be sampled by keeping the
current generator with probability $\lambda$ and using the remaining
mass to sample from the explicit completion bank. Only its probabilities
under the current generator are needed, computed with the same
termination and decoding rule as the base sampler.

\section{Experiments, diagnostics and reproducibility}
\label{app:protocol}

The generator is a conditional multilayer perceptron with 48 hidden units.
Each run fits an initial, long-tailed style distribution with nominal
correctness $0.8$. A fixed bank of 32 contexts supplies 16 samples per
context and generation. The 18 updates use 16 full-context optimizer
steps per generation at learning rate $0.003$ for the primary comparison.
The outcome potential is updated first for half the contexts at round 1,
then for the other half at round 7, and finally for all contexts at round
13. An event adds a factual penalty of $-1$ to incorrect values and an
outcome-specific utility drawn independently from $[-0.2,0.2]$. Bounds
on the potential follow from this range. The accumulated hard, plain
residual and inclusion residual arms share the same reference teacher,
sampled outcomes and contextual cache reset rule. The full table target
can evaluate every outcome and is an information rich reference rather
than a same budget competitor. Seeds 4000--4039 define the paired comparisons.

\paragraph{Character language models.}
The two layer causal Transformers have a hidden dimension of 64, four
attention heads, and 65 character tokens. The initial model trains for
900 AdamW steps on the first $80\%$ of Shakespeare. The old domain test
set is the final $10\%$. Training prefixes come from the first $80\%$ of
the adaptation corpus, with the final $20\%$ for testing. Out-of-vocabulary
characters are mapped to spaces. Each arm uses six updates with 256 prefixes
of length 32 each, and up to eight verifier draws per prefix. At rounds
1, 3 and 5, the deterministic score is $1$ for a sampled next character
matching the observed continuation and $e^{-1}$ otherwise. At other
rounds it is constant. We use 64 optimizer steps per fitted round,
minibatches of 16 and learning rate $5\times10^{-4}$. Seeds 500--519 on
Melville test the positive residual. Seeds 1300--1319 on Bryant test
the set conditioned variant. These two contrasts are listed in
Table~\ref{tab:character}.

\begin{table}[tb]
\centering\small
\caption{Final paired difference versus sampled fixed-reference training.
Loss is in nats per character. Each row summarizes 20 model initialization
and sampling pairs.}
\label{tab:character}
\begin{tabular}{@{}llrr@{}}
\toprule
Adaptation corpus & Evaluation corpus & Mean difference & Paired 95\% interval \\
\midrule
Melville & Shakespeare & $-0.0707$ & $[-0.0749,-0.0665]$ \\
Melville & Melville & $-0.0714$ & $[-0.0758,-0.0669]$ \\
Bryant & Shakespeare & $-0.0685$ & $[-0.0743,-0.0625]$ \\
Bryant & Bryant & $-0.0637$ & $[-0.0704,-0.0570]$ \\
\bottomrule
\end{tabular}
\end{table}

\paragraph{Pretrained language model.}
We use SmolLM2-135M from Hugging Face at revision \texttt{93efa2f097d5}.
The full model identifier and commit are in the accompanying configuration.
The frozen model contains 134,515,008 parameters. The rank-eight
output adapter has 397,824 trainable parameters and scale factor 2.
Its objective uses cached base logits and frozen hidden states, an exact
optimization shortcut for this output-only adaptation. Each round
draws 128 training prefixes of 32 tokens from the first $80\%$ of
\emph{Emma}. Each information round scores eight samples per prefix
against the true next token with weights $1$ and $e^{-1}$. A fitted round
uses 24 Adam steps with learning rate $10^{-3}$ and batch size 16.
Sets of 128 fixed prefixes from the held-out portion of each corpus are used
for evaluation. The final table provides matched fixed-teacher and
current-teacher controls (Table~\ref{tab:smol}). Across 20 runs with
seeds 2100--2119, each trained arm uses 3,072 verifier draws; cumulative
optimizer steps match within the fixed teacher and current teacher groups.
The two groups differ in the number of fitted rounds and the reference
distribution. Their comparison is descriptive. The seven reported
states per run include the shared initialization.

\begin{table}[tb]
\centering\small
\caption{SmolLM2 final means. Loss is in nats per subword. Retention is
the percent of reference rank 9--16 token alternatives keeping at least
half their initial mass. Both current-teacher methods skip neutral rounds.}
\label{tab:smol}
\begin{tabular}{@{}lrrrr@{}}
\toprule
& \multicolumn{2}{c}{Held-out loss} & \multicolumn{2}{c}{Retention (\%)} \\
Method & Shakespeare & Austen & Shakespeare & Austen \\
\midrule
Frozen initial model & 3.5019 & 3.7090 & 100.00 & 100.00 \\
Fixed teacher, sampled & 3.5564 & 3.7894 & 91.94 & 89.46 \\
Fixed teacher, residual & 3.5039 & 3.7097 & 100.00 & 100.00 \\
Fixed teacher, set-conditioned & 3.5034 & 3.7091 & 100.00 & 100.00 \\
Current teacher, sampled & 4.1768 & 4.4962 & 53.53 & 41.03 \\
Current teacher, set-conditioned & 3.5473 & 3.7328 & 86.95 & 85.44 \\
\bottomrule
\end{tabular}
\end{table}

\paragraph{Intervals and checks.}
Final effect intervals are percentile bootstraps with 30,000 draws of
whole paired seeds. They quantify within protocol variation in initialization
and sampling, conditional on the selected models and datasets.
With eight draws and a graded verifier, set conditioning reduced target mean
squared error by $46.4\%$ in a separate 100,000-batch simulation. Small discrete
batch enumeration independently verified the expected counts and the
corrected estimator mean. All recorded neutral current teacher parameter
checks passed. A proportional probability feedback experiment did not give
a clear improvement over a tuned fixed reference baseline. Grouped and
quantized memories also fell short of that baseline in exploratory tests.
These exploratory runs and all unselected arms are retained in the research
archive.

\paragraph{Complete-sequence audit.}
The earlier pilot contains 35 fitted lineages across two backends,
with 70 final model/seed/split prediction files. The SmolLM2 panel in
Figure~\ref{fig:audit} uses the repeated filter arm on its recorded
training-context split, averaged over two seeds. The audit recovers
absolute candidate probabilities by multiplying within candidate
probabilities by the candidate set's absolute mass. A complementary
event accounts for every other complete output. We protect both
value variants of the rarest style at $\rho=0.51$, and use truth
labels only for measurement. An independent constrained solver
and exhaustive small-event checks verify the numerical implementation
of the projection.

\end{document}